# Will the Ships Come Back? Hedging the Recovery Assumption at Contested Maritime Chokepoints

Jayabrata Bhaduri*, Emre Yusuf
*CapaCloud Corp, Wyoming, USA*
* Corresponding author: ceo@capa.cloud

## Abstract

When traffic through a maritime chokepoint falls sharply, planners who depend on the passage must decide within days whether to plan for a return to normal. We ask how often that assumption is right and what it costs when it is wrong. Using daily satellite-derived transit counts for 28 chokepoints from January 2019 to September 2026, we identify 334 sharp first-week falls at 26 passages and follow each for a further 60 days. The median fall keeps 24% of its first-week depth, but 28% of falls keep at least half (95% interval 21–36%), against 6% in a noise-only placebo. We then compare day-seven scenario forecasts. Assuming recovery is accurate for most falls and very wrong for a few. An equal-weight pool of a recovery scenario and a hold scenario has no significantly different average score from recovery, but large errors fall from 5.4% to 0.6% of falls, and losses are significantly lower for planners who need dependable throughput. We prove that equal weights minimise a bound on worst-case regret between the two scenarios. A case study of the July 2026 Red Sea attacks shows a jump-diffusion and two versions of a time-series foundation model centred near pre-event traffic while observed traffic stayed 25% below it. There, a simple hold scenario and PHINN-2, a topology-conditioned generative forecasting model, both did better than the pool. The pool is therefore insurance and not a best forecast. For sustainment planning in contested waters, the recovery assumption should be stated, priced and hedged.

*Keywords:* maritime chokepoints; military logistics; contested logistics; supply chain disruption; probabilistic forecasting; forecast combination; Red Sea

## Highlights

- We follow 334 sharp traffic falls at 26 maritime chokepoints for 60 days each
- 28% of falls keep at least half their first-week depth, against 6% under noise
- Hedging recovery with a hold scenario cuts large forecast errors from 5.4% to 0.6%
- Equal weights minimise a bound on worst-case regret between two scenarios
- In July 2026 most Red Sea generators centred on a recovery that did not come

# 1. Introduction

On 22 July 2026 a strike on the tanker *Encelia* marked the return of attacks on Saudi-linked shipping in the Red Sea (Al Jazeera, 2026). In the eight days from the strike, transits of the Bab el-Mandeb Strait averaged 29.5 a day, against 36.1 over the previous 90 days. Anyone moving cargo, fuel or forces through the strait then faced a practical question. Would the ships come back?

The question matters more for military logistics than the size of the initial fall. A sustainment planner can absorb a bad week from stocks. Two bad months require different action: rerouting around the Cape, forward positioning, contracting other lift, or allocating escorts. Those actions have lead times, so they must be chosen while the evidence is still a week old. Commercial supply chain managers face the same choice between waiting and switching (Tomlin, 2006).

Forecasting tools rarely state their answer to this question. A mean-reverting model assumes recovery through its structure. A model trained on ordinary commercial series may learn recovery from its data. A block bootstrap scaled to the latest week assumes the opposite. The planner sees a fan chart, and the assumption that drives it stays hidden.

We make that assumption explicit and measure it. The paper addresses three questions:

1. After a sharp first-week fall in chokepoint traffic, how much of the fall remains over the next 60 days?
2. Which day-seven scenario forecasts best: recovery to the pre-event level, holding at the new level, or a combination of the two?
3. How did current scenario generators, including a time-series foundation model and a generative forecasting model built for rare events, handle the July 2026 Red Sea shock?

The paper makes four contributions. First, it provides a base rate for the persistence of chokepoint traffic falls across 26 passages, with a placebo that separates real persistence from selection on noise. Published studies of chokepoint disruption have mostly examined one crisis at a time. Second, it introduces the *persistence share*, a unit-free measure of how much of an initial fall survives. Third, it offers a hedging rule that needs no training, with a short proof that equal weighting minimises a bound on worst-case regret, and evidence on where the rule pays and where it does not. Fourth, it scores seven scenario generators on the same Red Sea events and traces their errors to the level at which each one is centred.

Two results run against what we would have found convenient. Conflict does not explain persistence as cleanly as a first look suggests. In addition, the hedged pool that performs well across the panel was beaten by two other methods in the Red Sea case. We report both in full.

# 2. Related literature

## 2.1 Chokepoint disruption

Verschuur et al. (2025) estimate the systemic effects of disruptions at the world’s maritime chokepoints and show how concentrated the exposure is. Work on the Red Sea crisis that began in November 2023 documents diversion around the Cape and its effects on shipping networks and trade (Notteboom et al., 2024; Haralambides, 2024; Rodriguez-Diaz et al., 2024). Tran et al. (2025) estimate the supply chain costs of the 2021 Suez Canal blockage. For 2026, Cao et al. (2026) combine satellite radar with vessel tracking and report a 97% decline in traffic through the Strait of Hormuz. These studies measure impact, mostly after the event. We ask what could have been said on day seven, and we pool falls across passages so that the answer is a frequency and not an anecdote.

The measurements rest on vessel-tracking data. Automatic Identification System (AIS) records have been used to nowcast seaborne trade (Cerdeiro et al., 2020; Arslanalp et al., 2021) and to measure port disruption (Verschuur et al., 2020). They have a known weakness in contested waters, because vessels can disable their transponders, a practice documented at scale in fishing fleets (Welch et al., 2022).

## 2.2 Disruption duration in supply chain and military logistics

Supply chain risk research distinguishes the likelihood of a disruption from its consequences and its duration (Kleindorfer and Saad, 2005; Tang, 2006). Tomlin (2006) shows that the best mitigation strategy depends on whether disruptions are short and frequent or long and rare. Simchi-Levi et al. (2015) avoid estimating probabilities and instead ask how long each node can be down before the network suffers. The resilience literature treats recovery as a central property of the system (Christopher and Peck, 2004; Ponomarov and Holcomb, 2009; Dolgui et al., 2018; Hosseini et al., 2019), and Ivanov and Dolgui (2020) extend the argument to the long-run survival of intertwined networks. In most of this work, duration is an input. We estimate its distribution for one class of node.

Military operations research has long studied sea lines of communication under attack, from convoy routing (Danskin, 1962) to stochastic planning of sealift (Salmeron, 2009). Gürtlich and Lampl (2022) bring resilience concepts into military supply chain management, and Kovács and Spens (2007) make a related case for humanitarian operations, where demand and access are both uncertain. Such models need scenarios as inputs. Our results concern the quality of one of those inputs, the volume of commercial traffic that a passage will carry. This volume shapes the availability of chartered lift, the demand for escort and the density of shipping that needs protection.

### 2.3 Forecasting after a break

Forecasting theory explains why the recovery question is hard. After a shift in level, models that revert to an old mean fail systematically, while forecasts that adapt to the latest observations are more robust (Clements and Hendry, 1996, 2006). Adapting has its own cost, because a temporary shock is then treated as permanent. Pesaran and Timmermann (2007) analyse this trade-off through the choice of estimation window. Damped-trend methods compromise by shrinking an extrapolation (Gardner and McKenzie, 1989).

Combining forecasts is the standard response to not knowing which model is right (Bates and Granger, 1969; Clemen, 1989). Large forecasting competitions support it (Makridakis et al., 2020), and Petropoulos et al. (2022) review the evidence. For probability forecasts, the linear pool is the usual combination, and it is typically more dispersed than its components (Ranjan and Gneiting, 2010). In our setting that dispersion is an advantage. Two confident forecasts that disagree about level are each too narrow.

### 2.4 Generative scenarios for rare events

Generative models now supply scenarios as well. Time-series foundation models forecast unseen series without retraining (Das et al., 2024). Their record on rare events is mixed. In a study of severe geomagnetic storms, scenario paths from one such model tracked the recovery phase in the median, but their bands were far wider than the observed range, and a bootstrap of historical analogues matched the storm’s shape slightly more often (Bhaduri, 2026b).

A second line of work builds the structure of rare events into the generator. Rare events offer few training examples, so the model needs another source of information about what they look like. PHINN takes it from topology. It conditions a flow-matching model (Lipman et al., 2023) on Betti curves, which summarise the shape of a series through persistent homology, and its authors report better topological fidelity than statistical and diffusion baselines on financial and epidemiological data (Yusuf et al., 2026). Its successor, PHINN-2, is a generative forecasting model. It separates the size of an event, drawn from an extreme-value distribution, from its shape, described by a skeleton of peaks and troughs. On five held-out geomagnetic storms the skeleton improved forecasts relative to conditioning on severity alone, although the gain varied widely between training runs (Bhaduri, 2026c).

How far topological descriptors help appears to depend on the domain. They have been proposed for electroencephalography during sleep (Takahashi et al., 2026), where a later pre-registered test found a modest signal that added nothing detectable to standard spectral features (Bhaduri, 2026a).

Maritime traffic is a further domain, and one in which the outcome matters to planners. We know of no published comparison of either class of generator with simple benchmarks on chokepoint shocks.

# 3. Data

## 3.1 Transit counts

We use daily transit counts from IMF PortWatch, which derives them from satellite AIS (Arslanalp et al., 2021; Verschuur et al., 2025). The panel covers 28 chokepoints from 1 January 2019 to 30 September 2026. We obtained it from a public mirror and checked it against counts downloaded directly from the source for the Bab el-Mandeb Strait, the Suez Canal and the Cape of Good Hope. All 8,490 overlapping passage-days agree exactly. The analysis uses total transits by all vessel types.

## 3.2 Falls and the persistence share

Let $x(t)$ be the number of transits on day $t$ at a given passage. For a candidate onset day $t$, we define the pre-event level $b$ as the mean over the previous 90 days, the first-week level $f$ as the mean over days 0 to 7, and the later level $l$ as the mean over days 8 to 67. The depth of the fall is

$$d = 1 - \frac{f}{b} \quad (1)$$

and the persistence share is

$$\varphi = \frac{b - l}{b - f} \quad (2)$$

A value of $\varphi = 0$ means that traffic returned on average to its pre-event level. A value of $\varphi = 1$ means that the first-week fall held. Values above one indicate a deepening fall, and values below zero indicate traffic above the pre-event level.

An *episode* begins on the first day at which $d \geq 0.15$ and $b \geq 10$ transits a day. We scan each series forward and skip 68 days after each onset, so that episodes at one passage do not overlap. This yields 334 episodes at 26 passages. The definition uses only information available on day seven, which means that a planner could apply it in real time. The measure is undefined when there is no first-week fall. This matters in Section 5.4, because three of the four Red Sea events had none or almost none.

## 3.3 Order of the analysis

The study was not registered. The definitions in Section 3.2, the depth thresholds and the four benchmark forecasts were written down before the panel was analysed, but after the authors had seen all Red Sea scores. The conflict comparison (Section 5.3), the placebo, the seasonal check, the regret analysis and the two lower planning quantiles were added after the main panel results were known. We label these analyses exploratory.

# 4. Methods

## 4.1 Two anchors and a pool

We build scenario ensembles of 1,000 paths for days 8 to 67, using only data up to day seven. Two of them differ in a single respect, the level on which they are centred.

Let $r(t)$ be the ratio of transits on day $t$ to the mean of the preceding 28 days. We collect these ratios over the two years before onset at the same passage and resample them in contiguous seven-day blocks, which preserves the weekly pattern (Künsch, 1989). A resampled path $R(h)$, for horizon $h$, is multiplied by a level:

$$Y_{hold}(h) = f \cdot R(h), \quad Y_{rec}(h) = b \cdot R(h) \quad (3)$$

The *hold anchor* assumes that the first week is the new normal. The *recovery anchor* assumes an immediate return to the old one. Neither is realistic as a description of dynamics. They are the two poles between which more elaborate models place themselves. The *hedged pool* gives them equal weight. With $G$ denoting a predictive distribution function,

$$G_{pool} = ½\, G_{hold} + ½\, G_{rec} \quad (4)$$

We also include a mean-reverting jump-diffusion on the logarithm of transits (Merton, 1976), fitted to the last 365 days. It represents the common practice of fitting a stochastic process to recent history.

## 4.2 Scoring

The main score is the continuous ranked probability score (CRPS), a proper score that generalises absolute error to distributions (Gneiting and Raftery, 2007). For a predictive distribution $G$ with independent draws $Y$ and $Y'$, and an outcome $y$,

$$CRPS(G, y) = E|Y - y| - ½\, E|Y - Y'| \quad (5)$$

Lower is better. We average over the 60 days and, in the panel, divide by $b$ so that passages of different size are comparable. We also report the share of days inside the 5–95% band, whose nominal value is 90%, and the bias of the ensemble mean, following the principle that forecasts should be as sharp as possible subject to calibration (Gneiting et al., 2007).

To connect scores with decisions, we use the quantile loss. A planner commits to a throughput $q$ and pays for error in either direction:

$$L_{\alpha}(q, y) = \alpha\,(y - q)^{+} + (1 - \alpha)(q - y)^{+} \quad (6)$$

The optimal commitment is the $\alpha$-quantile of the predictive distribution (Gneiting, 2011). This is the newsvendor problem, in which $\alpha$ is the critical ratio (Ban and Rudin, 2019). Both ends of the range have a logistics meaning. A sustainment planner who *relies on* throughput suffers when traffic is lower than planned and therefore uses a low $\alpha$. A planner who *provides for* traffic, such as an escort commander or canal pilot service, suffers when more ships arrive than planned and therefore uses a high $\alpha$.

## 4.3 Why equal weights

Suppose the planner cannot tell on day seven which anchor will prove better. Let $S$ be the CRPS of a forecast for the realised path, and define the regret of a pool with weight $w$ on the hold anchor as its score minus that of the better anchor.

*Proposition.* Let $\Delta = |\mathrm{S(hold)} - \mathrm{S(rec)}|$. The regret of the pool with weight $w$ is at most $(1 - w)\Delta$ if the hold anchor is better and at most $w\Delta$ if the recovery anchor is better. The weight that minimises the larger of these two bounds is $w = ½$, for which regret never exceeds $\Delta/2$.

*Proof.* The CRPS can be written as the integral over $z$ of $(G(z) - 1\{y \le z\})^2$, which is convex in $G$. Therefore $\mathrm{S(pool)} \le w\mathrm{S(hold)} + (1 - w)\mathrm{S(rec)}$. Subtracting $\mathrm{S(hold)}$ when the hold anchor is better gives $(1 - w)\Delta$, and subtracting $\mathrm{S(rec)}$ when the recovery anchor is better gives $w\Delta$. The maximum of $(1 - w)\Delta$ and $w\Delta$ is smallest at $w = ½$. Averaging over days preserves the inequality. ■

The result is simple and applies to any score that is convex in the forecast, including the quantile-weighted versions of the CRPS. It does not say that the pool is the best forecast. It says that a planner who cannot rank the anchors gives up at most half of the difference between them, whereas a planner who picks one can give up all of it. A planner with reliable information about which anchor is better should use it.

## 4.4 Inference

Episodes at the same passage are not independent. We therefore resample whole passages with replacement and report 95% percentile intervals (cluster bootstrap; Cameron et al., 2008), using 1,000 to 2,000 replications. For the single Red Sea event, we resample seven-day blocks of days within the event. Those intervals describe uncertainty about the average score over the 60 days *of that event*. They say nothing about other events.

## 4.5 Scenario generators in the Red Sea case

The case study scores seven generators on the Bab el-Mandeb Strait, each with 1,000 paths. Three are variants of PHINN-2 (Bhaduri, 2026c), adapted to daily transits. The model draws a severity from an extreme-value distribution (Pickands, 1975), draws a skeleton of peaks and troughs described by persistent homology (Edelsbrunner et al., 2002; Cohen-Steiner et al., 2007), and generates paths for three linked passages by conditional flow matching with heavy-tailed noise. A verification step rejects paths that depart from the skeleton. It differs from the original PHINN (Yusuf et al., 2026), which conditions on Betti curves and does not draw severity from an extreme-value model. Its training data end on 30 June 2026. The second variant widens the tolerance of the verification step and was devised after the results were seen. The third removes the skeleton and the verification step and conditions on severity alone.

Two generators are versions 3.0 and 2.5 of TimesFM, a time-series foundation model (Das et al., 2024), used without retraining. Paths are drawn one day at a time from the predicted quantiles. The remaining two are the jump-diffusion and a block bootstrap that holds the first-week level, with blocks from 2019–2022. We add the recovery anchor and the pool, built from the same bootstrap paths. PHINN-2 observed traffic at Suez and the Cape as well as Bab el-Mandeb, whereas the other generators observed Bab el-Mandeb only.

Four events are scored, with onset dates taken from reported incidents and not from the traffic data: the sinking of two bulk carriers (6 July 2025), the pause in attacks after the Gaza ceasefire (10 October 2025), the start of the Iran war (28 February 2026) and the resumption of attacks (22 July 2026). Only the last falls after the end of PHINN-2’s training data.

# 5. Results

## 5.1 Most falls fade, but more than a quarter do not

Table 1 answers the first question. The median episode retains 24% of its first-week fall over the following 60 days. Recovery is therefore the right central expectation. However, 28% of episodes retain at least half of the fall. The result changes little with the depth threshold, the minimum traffic level or the exclusion of the three Red Sea corridor passages.

**Table 1. Persistence of first-week traffic falls**

| Sample | Falls | Passages | Median $\varphi$ [95% CI] | Share $\varphi \geq 0.5$ [95% CI] |
| --- | --- | --- | --- | --- |
| Main (depth ≥ 15%) | 334 | 26 | 0.24 [0.19, 0.34] | 28% [21, 36] |
| Depth ≥ 10% | 523 | 26 | 0.25 [0.18, 0.29] | 31% [27, 37] |
| Depth ≥ 20% | 195 | 25 | 0.24 [0.16, 0.38] | 29% [17, 40] |
| Depth ≥ 25% | 115 | 22 | 0.30 [0.19, 0.52] | 36% [19, 51] |
| Pre-event level ≥ 20 a day | 247 | 21 | 0.23 [0.15, 0.36] | 30% [22, 39] |
| Excluding Red Sea corridor | 304 | 23 | 0.24 [0.17, 0.31] | 27% [19, 36] |
| No similar fall a year earlier* | 147 | 26 | 0.22 [0.07, 0.36] | 28% [19, 38] |
| Placebo: noise only* | 234 | – | 0.07 | 6% |

Notes: $\varphi$ is the share of the first-week fall that remains on average over days 8–67. Intervals are from a cluster bootstrap by passage. Rows marked * are exploratory. The seasonal row keeps episodes with no fall of 10% or more within a week of the same date one year earlier and drops episodes without a prior year of data.

Two objections deserve an answer. The first is selection. Choosing days on which traffic was low guarantees some rebound, even if nothing happened. We therefore built placebo series with a constant level and each passage’s own day-to-day noise from 2019, and applied the same detection rule. The placebo also produces falls, 234 of them, but only 6% have $\varphi \geq 0.5$ (Figure 1). Persistence in the real data is well above what noise produces. The placebo also shows that a 15% threshold admits many falls that are only noise, so the panel’s average recovery rate is partly the fading of noise. It should not be read as the recovery rate from real shocks alone.

The second objection is seasonality, since holidays and weather produce falls that end on schedule. Excluding episodes with a similar fall one year earlier leaves 147 episodes and nearly the same results. Finally, the depth of the first-week fall is almost unrelated to persistence (Spearman correlation 0.08). A deep first week is not, in this panel, evidence of a long disruption.

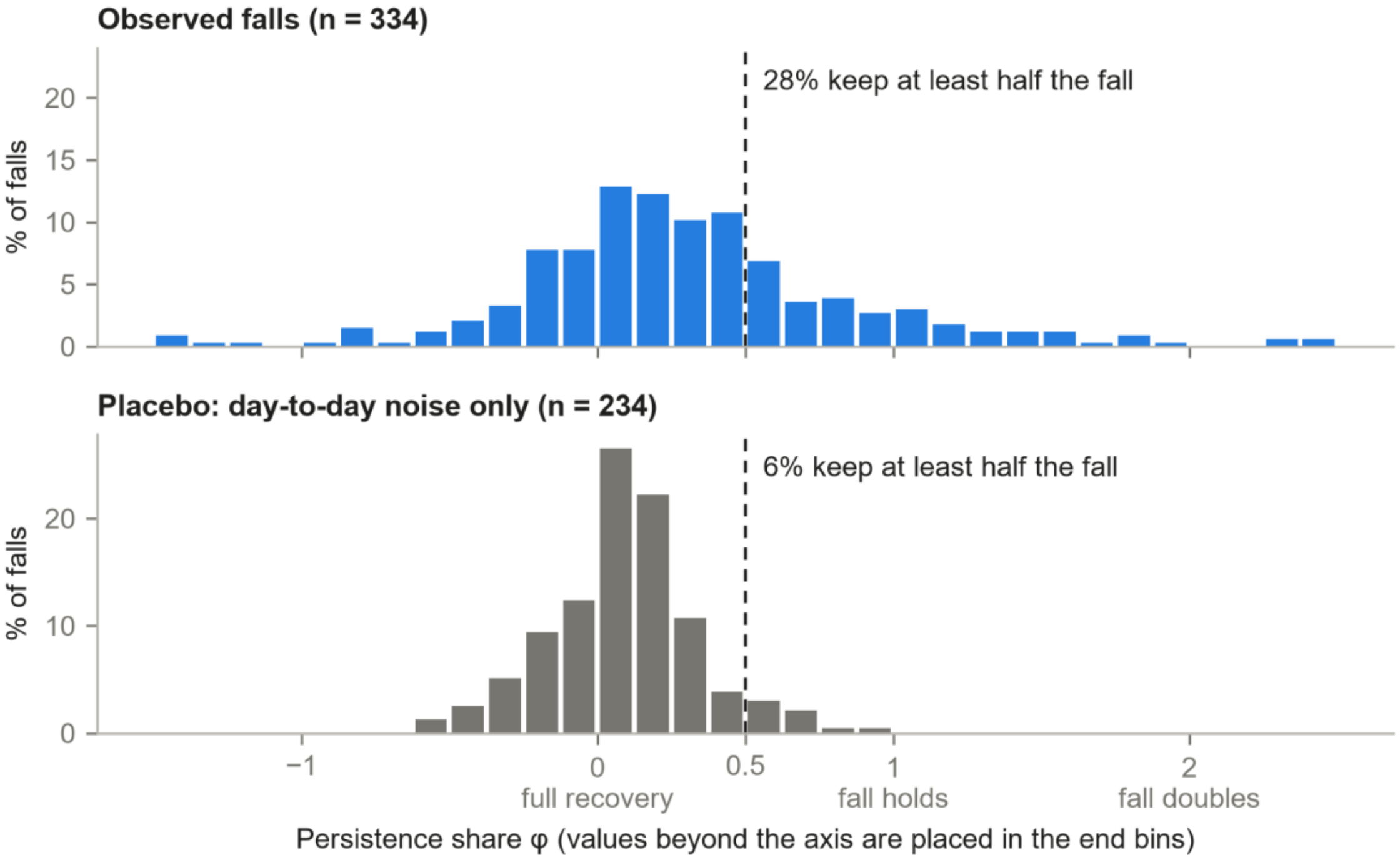

Figure 1. Distribution of the persistence share across 334 observed falls (top) and 234 falls detected in placebo series that contain only day-to-day noise (bottom).

## 5.2 Hedging matches recovery on average and removes most large errors

Table 2 compares the four day-seven forecasts. The pool has the lowest average CRPS. Its advantage over the hold anchor is clear (difference 2.1% of pre-event traffic, 95% CI 1.5 to 2.7), and its advantage over the jump-diffusion is small (0.9, CI 0.1 to 1.9). Its advantage over the recovery anchor is not statistically significant (0.7, CI −0.1 to 1.6). On average accuracy alone, the case for hedging a recovery assumption is therefore weak.

**Table 2. Day-seven forecasts across 334 falls**

| Forecast | CRPS | CRPS, $\varphi < 0.5$ | CRPS, $\varphi \geq 0.5$ | Band coverage | Bias | Falls with regret > 10 |
| --- | --- | --- | --- | --- | --- | --- |
| Hold anchor | 16.1 | 17.1 | 13.7 | 70% | −11.5 | 4.5% (15) |
| Recovery anchor | 14.7 | 12.8 | 19.5 | 84% | +7.1 | 5.4% (18) |
| Jump-diffusion | 14.9 | 13.8 | 17.9 | 85% | +4.6 | 4.8% (16) |
| Hedged pool | 14.0 | 13.7 | 14.9 | 86% | −2.2 | 0.6% (2) |

Notes: CRPS, bias and regret are percentages of pre-event traffic, averaged over days 8–67 and then over falls. Lower CRPS is better. Coverage is the share of days inside the 5–95% band (nominal 90%). Regret is measured against the better of the two anchors for each fall. Counts of falls are in parentheses.

The case rests on the tail. We count a large error when a forecast’s CRPS exceeds that of the better anchor by more than 10% of pre-event traffic. The recovery anchor makes such an error in 18 of 334 falls and the hold anchor in 15. The pool does so in two. The difference between recovery and the pool is 4.8 percentage points (95% CI 1.7 to 8.5). Figure 2 shows the whole distribution. The recovery anchor is more often close to the better choice, and its worst case is a regret of 67% of pre-event traffic, against 15% for the pool. The bound in Section 4.3 holds in every episode. The worst case for recovery is the Strait of Hormuz in March 2026. Excluding that episode does not change the comparison of average scores.

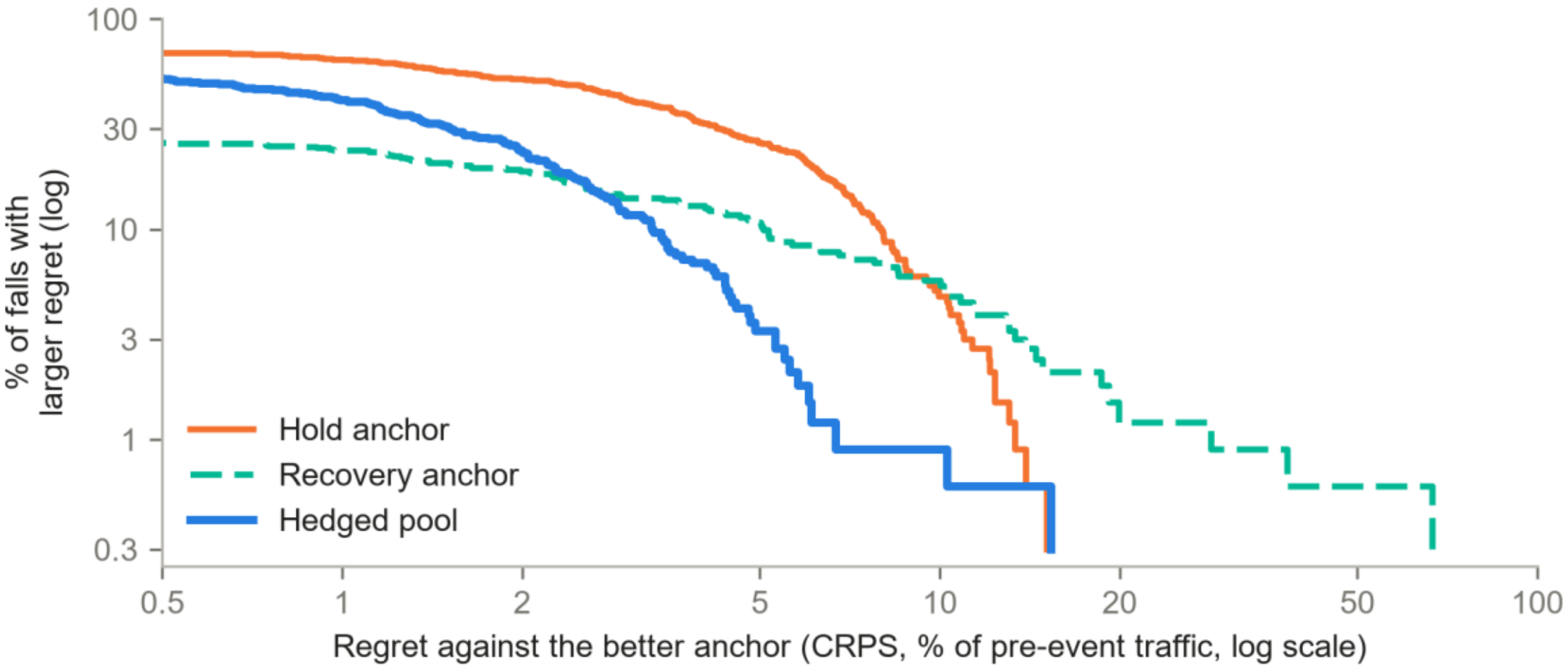

Figure 2. Share of falls whose regret exceeds a given size. Regret is the CRPS of a forecast minus that of the better anchor. Both axes are logarithmic.

Table 3 translates the scores into planning losses. The value of hedging depends on which side of the forecast hurts. For a planner who relies on throughput ($\alpha$ of 0.1 or 0.2), planning on recovery costs significantly more than the pool, by 15% and 11% respectively. For a planner who provides capacity for traffic ($\alpha$ of 0.8 or 0.9), the two are indistinguishable, and planning on a hold is clearly worse. The recovery assumption is therefore least safe for the user who depends on the passage most.

**Table 3. Planning loss by critical ratio across 334 falls**

| Forecast | $\alpha = 0.1$ | $\alpha = 0.2$ | $\alpha = 0.5$ | $\alpha = 0.8$ | $\alpha = 0.9$ |
| --- | --- | --- | --- | --- | --- |
| Hold anchor | 4.39 | 7.07† | 10.88† | 9.17† | 6.69† |
| Recovery anchor | 5.01† | 7.60† | 10.11 | 7.13 | 4.74 |
| Jump-diffusion | 4.69† | 7.18† | 10.25 | 7.70† | 5.15† |
| Hedged pool | 4.35 | 6.84 | 9.74 | 7.12 | 4.70 |

Notes: Mean quantile loss for a constant commitment over days 8–67, as a percentage of pre-event traffic. Low $\alpha$: the planner relies on throughput. High $\alpha$: the planner provides capacity for traffic. † marks a 95% cluster-bootstrap interval for the difference from the pool that excludes zero. The columns $\alpha = 0.1$ and 0.2 are exploratory. No adjustment is made for multiple comparisons.

### 5.3 Conflict: a warning that is weaker than it looks

The largest persistent falls in the panel come from passages affected by war: Hormuz in March 2026 (depth 89%, $\varphi = 0.99$), Bab el-Mandeb (28%, $\varphi = 1.31$) and Suez (29%, $\varphi = 0.96$) in February 2024, and the Kerch Strait repeatedly. This pattern suggests a simple rule: hold in conflict, recover otherwise. Because the data suggested the rule, the following analysis is exploratory.

We label an episode *conflict-exposed* if it began on or after the start of an armed conflict that involved attacks on, or restrictions of, merchant shipping at that passage. The start dates are 24 February 2022 for Kerch and the Bosporus, 19 November 2023 for Bab el-Mandeb and Suez, and 28 February 2026 for Hormuz. This gives 35 exposed episodes at five passages. The Cape of Good Hope receives diverted traffic and is not labelled.

**Table 4. Conflict exposure and persistence (exploratory)**

| Comparison | Falls, exposed | Falls, other | Share $\varphi \geq 0.5$, exposed | Share $\varphi \geq 0.5$, other |
| --- | --- | --- | --- | --- |
| All passages | 35 | 299 | 49% | 26% |
| The five passages only, before and after exposure | 35 | 37 | 49% | 49% |
| All passages, without Kerch | 24 | 288 | 42% | 25% |
| All passages, depth $\geq$ 20% | 27 | 168 | 63% | 24% |

Notes: One-sided randomisation p-values, obtained by reassigning the exposure dates to randomly chosen passages, are 0.043 for all passages, 0.12 without Kerch and below 0.001 at depth $\geq$ 20%.

Across all passages, 49% of exposed falls persist against 26% of the others (Table 4). Reassigning the exposure dates to randomly chosen passages gives a one-sided p-value of 0.04. The second row undermines a causal reading. At the same five passages, falls *before* exposure persisted just as often. The association is also sensitive to the sample. It is stronger among deeper falls and no longer significant when Kerch is removed. The evidence fits the view that some passages have persistent falls, for reasons that include but are not limited to war. Figure 3 shows how wide the spread is within each passage.

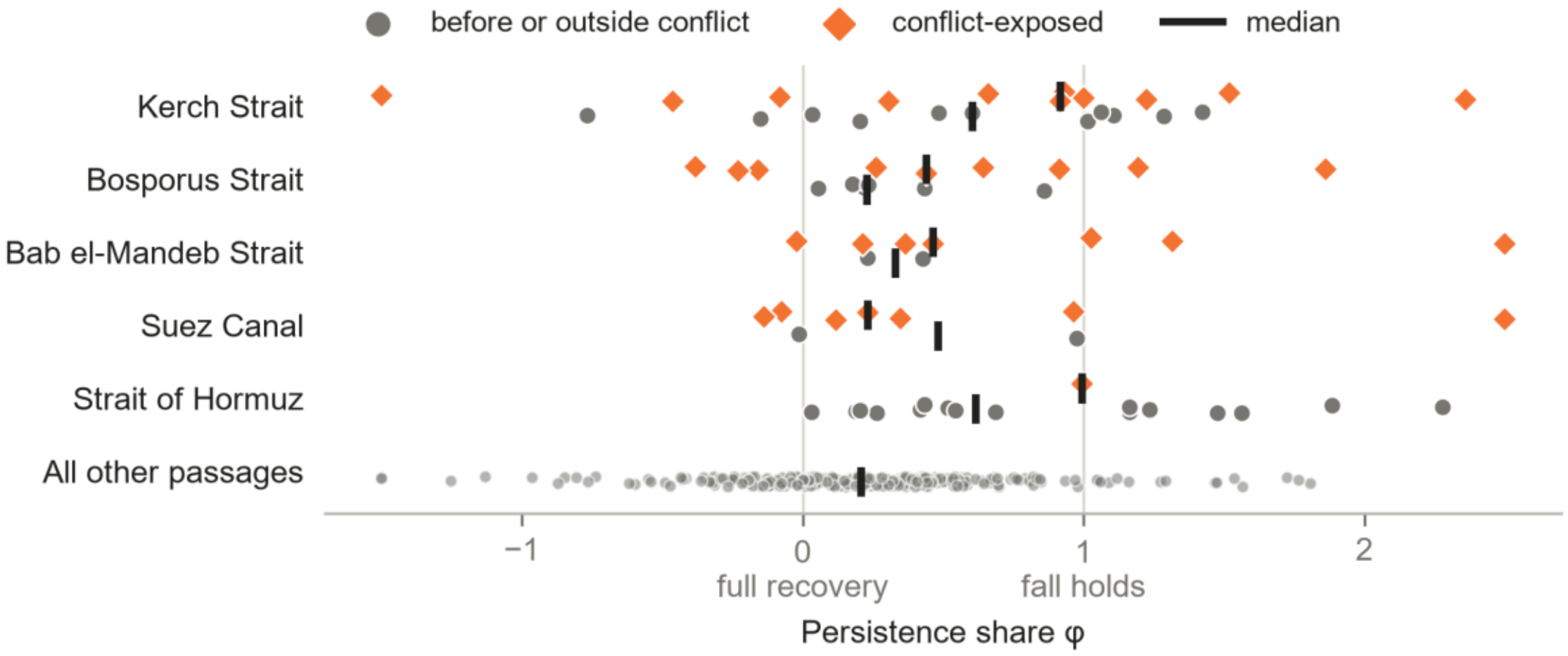

Figure 3. Persistence share by passage, before and after conflict exposure. Values beyond the axis are placed at its ends. Vertical bars are medians.

The rule “hold if exposed, recover otherwise” has an average CRPS of 14.3, against 14.0 for the pool, and the difference is not significant (0.2, CI −0.2 to 0.6). Within the exposed group, holding beats assuming recovery (18.4 against 22.8) but only equals the pool (18.3). Even with the benefit of hindsight in choosing the rule, knowing that a passage is in a conflict zone does not improve on hedging.

### 5.4 The Red Sea, July 2026

The case study asks how actual generators behave. Only one of the four Red Sea events is informative about recovery. After the onset dates of July 2025, October 2025 and February 2026, first-week traffic at Bab el-Mandeb was respectively 6% above, 1% above and 7% below its pre-event level. There was no substantial fall to recover from. In July 2026 traffic fell by 18%, and it then averaged 27.0 transits a day over days 8 to 67, below even the first week ($\varphi = 1.37$).

**Table 5. Scenario generators after the attacks of 22 July 2026, Bab el-Mandeb**

| Generator | CRPS | Difference from pool [95% CI] | Bias | Band coverage | Loss, α = 0.2 | Loss, α = 0.8 |
| --- | --- | --- | --- | --- | --- | --- |
| PHINN-2 | 3.51 | −1.30 [−2.18, −0.69] | +1.3 | 92% | 1.56 | 1.92 |
| PHINN-2, wider tolerance* | 3.97 | −0.85 [−1.59, −0.30] | +3.5 | 93% | 1.65 | 2.12 |
| PHINN-2, severity only | 5.97 | +1.15 [−0.14, 2.17] | +6.5 | 75% | 2.70 | 2.40 |
| TimesFM 3.0 | 5.89 | +1.08 [0.89, 1.25] | +7.9 | 62% | 3.09 | 2.69 |
| TimesFM 2.5 | 5.74 | +0.93 [0.73, 1.15] | +7.6 | 68% | 2.96 | 2.63 |
| Jump-diffusion | 6.00 | +1.19 [0.99, 1.41] | +8.3 | 60% | 3.26 | 2.74 |
| Hold anchor | 3.66 | −1.15 [−1.61, −0.72] | +2.6 | 70% | 2.03 | 1.64 |
| Recovery anchor | 7.26 | +2.44 [2.02, 2.90] | +9.2 | 40% | 4.71 | 2.65 |
| Hedged pool | 4.81 | – | +5.9 | 70% | 2.63 | 2.18 |

Notes: Units are transits a day. Observed mean over days 8–67: 27.0; pre-event mean: 36.1. Intervals come from a moving-block bootstrap within this one event and do not generalise to other events. The hold anchor here uses ratio blocks from 2019–2022. * devised after the results were seen.

The generators divide by level (Table 5, Figure 4). The jump-diffusion, both TimesFM versions and the severity-only variant were centred 6 to 8 transits above the outcome, close to the pre-event mean. Their bands were not especially narrow. The jump-diffusion’s band was as wide as that of PHINN-2, about 22 transits, but it covered 60% of days against 92%. Width does not help a forecast that is centred on the wrong level.

The best two forecasts were very different in kind. PHINN-2, the most elaborate generator, and the hold anchor, which resamples past variation around the first-week mean, had similar CRPS (3.51 and 3.66). PHINN-2 had better coverage, and the hold anchor had the lowest loss for a planner providing capacity. The severity-only variant, which lacks PHINN-2’s skeleton and verification step, was among the weaker forecasts in July 2026. It was, however, the best of all generators on the three earlier events (CRPS 2.11, 3.44 and 3.23, against 2.84, 4.37 and 4.21 for PHINN-2). Those events lie inside the training period of PHINN-2. The skeleton improved forecasts of geomagnetic storms (Bhaduri, 2026c), but our four events do not settle whether it helps with maritime traffic.

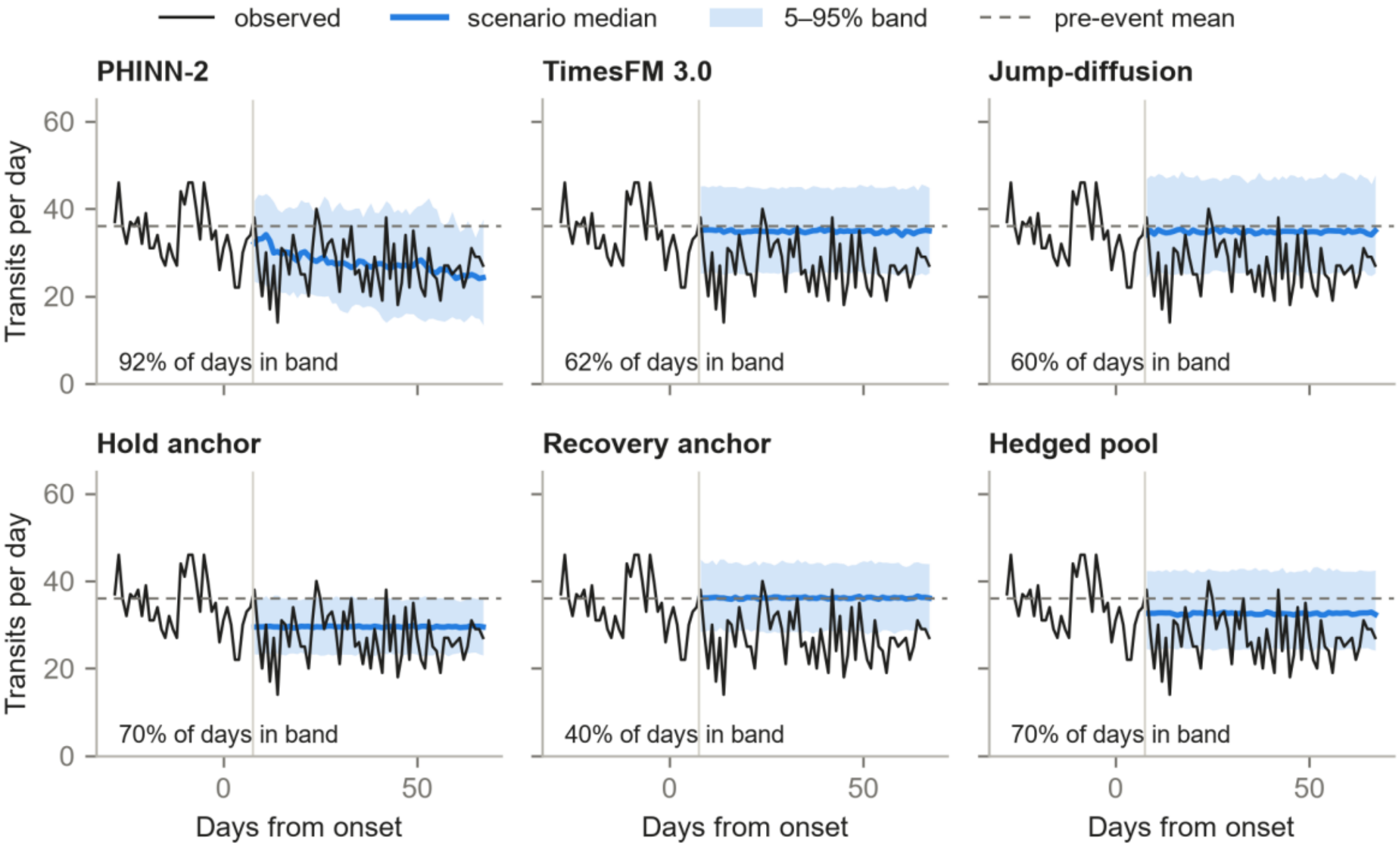

Figure 4. Bab el-Mandeb transits after 22 July 2026 with six day-seven scenario ensembles. The vertical line marks the start of the forecast.

The pool came fourth of nine. This is what the proposition allows: it did better than assuming recovery (4.81 against 7.26) and worse than the anchor that turned out to be right (3.66). Its regret, 1.15, is below the bound of 1.80. A planner who had assumed that the fall would hold would have done better in July 2026, and significantly worse on average across the panel.

## 6. Implications for logistics planning

*State the recovery assumption.* Every scenario tool places its forecast somewhere between hold and recovery. A planning staff can locate it by comparing the tool’s median path with the pre-event level and the first-week level. In July 2026 this check would have shown on day seven that four of seven generators expected an almost complete return. The check needs no access to the model’s internals.

*Hedge by default and depart from the hedge for a reason.* The pool can be computed in a spreadsheet from public data. It is a sensible starting point when nothing distinguishes the two anchors. Specific intelligence, such as a declared blockade, a mined channel or a negotiated reopening, is a reason to shift the weight. Neither the depth of the first week nor the label “conflict zone” proved to be an adequate reason in our data.

*Match the quantile to the role.* For the July 2026 event, the throughput that the recovery anchor put at 80% dependable was 32 transits a day. The hold anchor put it at 26, the pool at 28 and PHINN-2 at

22. Observed traffic averaged 27. These differences are larger than those that usually separate competing models, and they fall on the planner who has the least slack. The same staff may need both ends of the distribution: a low quantile for the lift it can count on, and a high quantile for the shipping it may have to protect.

*Ask vendors for a benchmark.* A foundation model with far more parameters than any benchmark here did not beat a hold scenario on the one event where the level shifted. One event cannot rank models. A test of the same model family on geomagnetic storms also found that a simple bootstrap was hard to beat (Bhaduri, 2026b). Together these results are enough to justify a procurement rule that any scenario generator be compared with the two anchors and the pool on past shocks before its output informs a plan.

Transit counts are a measure of commercial traffic, not of military access. A naval convoy may pass when merchant ships stay away, and a passage with normal traffic may still be closed to a belligerent. The counts are best used as an input to estimates of chartered lift, port congestion and protection demand.

## 7. Limitations

*Measurement.* AIS counts miss vessels that switch off their transponders, and this is most likely in the waters that interest us most. Part of a measured fall may be ships that went dark and not ships that stayed away, so our results describe observable traffic. When tankers are excluded, the July 2026 fall is 8% in the first week and persists ($\varphi = 2.14$), and the ranking of PHINN-2 and the hold anchor ahead of TimesFM and the jump-diffusion is unchanged.

*Episode definition.* The baseline is a trailing 90-day mean, so a slow decline before onset lowers it, and repeated falls at one passage are measured against levels that are already depressed. The detected Hormuz onset, for example, is 30 March 2026, a month after the war began, because of the rule that separates episodes. The panel also mixes causes that a planner would distinguish, including weather, holidays, accidents, drought and war. Averages over such a mixture are a starting point for judgement and do not replace it.

*Case study.* Only one event falls outside the training period of PHINN-2, and the four Red Sea events had already been scored for other models before PHINN-2 was applied to them. The evaluation was therefore neither registered nor blind. PHINN-2 was developed by the research group that carried out this evaluation, PHINN-2 saw two more series than its competitors, and TimesFM may have been trained on data that overlap the earlier events. The July 2026 result also depends on the onset date. Moving it to 5 or 20 July leaves $\varphi$ above one (2.00 and 1.21).

*Exploratory analysis.* The conflict comparison, the lower planning quantiles and the regret threshold of 10% were chosen after the main results were seen. They should be confirmed on new falls. The panel definition can be applied unchanged to future data, which makes such a confirmation straightforward, and we would encourage registering it in advance.

## 8. Conclusion

The ships usually come back. Across 334 sharp falls at 26 chokepoints, the typical one had lost about three-quarters of its depth within the following two months. More than one in four had not lost even half. On day seven, neither the depth of the fall nor the presence of conflict reliably told the two apart.

A planner who assumes recovery will be right most of the time and occasionally wrong by a large margin, in the direction that hurts those who depend on the passage. Mixing the recovery scenario with one in which the fall holds costs nothing measurable on average and removes most of those large errors. It is not the best forecast for any particular crisis, and in the Red Sea in July 2026 it was not. Its value is that it does not require the planner to know, a week into a crisis, what kind of crisis it is.

Two extensions seem most useful. One is to learn when to move away from equal weights, using information that traffic counts do not contain, such as insurance premia, naval warnings and the stated intentions of the parties. The other is to carry these distributions into sealift and prepositioning models, to measure what the recovery assumption costs in days of supply.

## Data and code availability

Transit counts are published by IMF PortWatch. Every scenario path used in the case study, with the code that scores it, is in a public repository (https://github.com/jaybhaduri/Corridor-Scenario-Benchmark). The panel analysis code, episode list and scores will be deposited in the same repository before publication. An implementation of PHINN-2 for geomagnetic storms is public (Bhaduri, 2026c). The code and trained weights of the maritime version used here are proprietary and are not released. Its generated paths are released, so all reported scores can be recomputed, but the paths themselves cannot be regenerated by third parties.